\documentclass[runningheads]{llncs}
\usepackage[rgb]{xcolor}
\usepackage[T1]{fontenc}
\usepackage{graphicx}

\usepackage{float}
\usepackage{array}
\usepackage{subcaption}
\usepackage{adjustbox}
\usepackage{soul}
\usepackage{enumitem}
\usepackage{amsmath}

\usepackage{tabularray}
\usepackage{multirow}

\usepackage{hyperref}
\begin{document}

\title{Training Mask Design Influences Generalization More Than Training Accuracy in Neuron Segmentation
\thanks{This research has been partially funded by the Council of Gijón through the University Institute of Industrial Technology of Asturias (IUTA) grants SV-25-GIJON-1-14, SV-25-GIJON-1-02, SV-24-GIJON-1-05, SV-24-GIJON-1-18, SV-24-GIJON-1-16, SV-23-GIJON-1-09, SV-22-GIJON-1-19, and SV-21-GIJON-1-19, and by Principado de Asturias, grant SV-PA-21-AYUD/2021/50994.}}

\author{
Gerard Villarroya-Piqué\inst{1, 6}
\and 
V{\'i}ctor M. Gonz{\'a}lez \inst{1, 6}
\and 
Esther Serrano-Pertierra \inst{2, 5}
\and
Antonello Novelli \inst{3, 5, 6}
\and
M. Teresa Fern{\'a}ndez-S{\'a}nchez \inst{2, 5, 6}
\and
Angel Rio-Alvarez \inst{4, 6}
\thanks{Corresponding author (rioangel@uniovi.es)}
}

\institute{ 
Electrical Engineering Department, University of Oviedo, Spain\\
\email{\{vmsuarez, uo244753\}@uniovi.es}
\and 
Biochemistry and Molecular Biology Department, University
of Oviedo, Spain\\
\email{\{serranoesther, mfernandez\}@uniovi.es}
\and
Psychology Department, University of Oviedo, Spain\\
\email{anovelli@uniovi.es}
\and 
Computer Sciences Department, University of Oviedo, Spain\\
\email{rioangel@uniovi.es}
\and
University Institute of Biotechnology of Asturias (IUBA), University of Oviedo, Spain
\and
Biomedical Engineering Center (BME), University of Oviedo, Spain
}

\titlerunning{Training Mask Design in Neuron Segmentation}
\authorrunning{Villarroya-Piqué et al.}

\maketitle              

\begin{abstract}

Expert annotations are commonly treated as the optimal ground truth for training deep learning (DL) models. How they influence model robustness and cross-domain generalization is not well understood. In this work, we investigate how the geometric characteristics of segmentation labels affect the ability of DL models to generalize. Several YOLOv11-based instance segmentation models were trained and evaluated under progressively more challenging conditions, including cross-validation on differently annotated datasets, time-lapse microscopy images, and synthetic neuron-like images. 

Results show that models trained on algorithmically-generated labels achieve superior cross-domain robustness across all evaluation conditions, including validation across different neuronal cultures, time-lapse microscopy, and synthetic neuron-like images, despite lower in-distribution performance. Automatic label generation 
further provides a scalable alternative to manual annotation, with data-augmented models showing consistent generalization improvements as training set size increases. A controlled ablation of annotation geometry 
reveals that neither perfectly regular nor excessively noisy contours are sufficient for robust generalization, suggesting that the advantage of algorithmically-generated labels arises from a balance between geometric consistency and natural morphological variability.

These findings challenge a common assumption in biomedical image analysis: that higher annotation fidelity leads to better model generalization. The results suggest that annotation strategy determines model transferability more strongly than annotation precision, and that labels encoding geometric invariants of the target structure produce more robust models than detailed expert delineations. The proposed pipeline additionally provides a scalable alternative to manual annotation, enabling the rapid generation of training data for automated long-term neuronal viability analysis.

\end{abstract}


\section{Introduction}
\label{sec:int}

In order to analyze the neurotoxicity of chemical compounds, viability assays are common, where neurons are exposed to a given chemical and the fraction of surviving neurons is monitored over time. This task requires substantial manual effort from researchers, as the analysis relies on the manual identification of viable neurons in microscopy images of the culture. The most common imaging technique used for these experiments is phase-contrast microscopy, which generates images with dense visual features. Consequently, conducting sustained experiments is challenging without an automated pipeline. To facilitate neuron identification, cultures are often complemented with staining techniques that mark viable neurons \cite{Jones1985,TesisCabrera}. While this shows the relevant neurons through fluorescence, it is itself cytotoxic and makes the culture unusable for future analysis.

In this context, deep learning (DL) methods \cite{Zargari2023} and computer vision algorithms \cite{Bouchet2020} have been used to simplify the researcher's task. Once trained on annotated datasets, the models are able to automatically analyze new datasets, substantially reducing the need for manual labeling.

Considering the nature of the labels themselves, questions arise regarding whether highly precise annotations are actually beneficial. Experts typically annotate neuronal cell bodies based on visual interpretation, which can include context-dependent decisions influenced by local contrast, debris, or subjective judgment. In contrast, labels derived from complementary imaging modalities or computational heuristics often emphasize stable geometric features. These two labeling philosophies may lead to different generalization behaviors when models are confronted with previously unseen image distributions. This raises a fundamental question that has received little systematic attention: does annotation precision improve model generalization, or does it encode dataset-specific variability that limits transferability?

\begin{figure}
\centering
\includegraphics[alt={Flowchart of the paper experiments, showing how each model contributes.},width=0.8\linewidth]{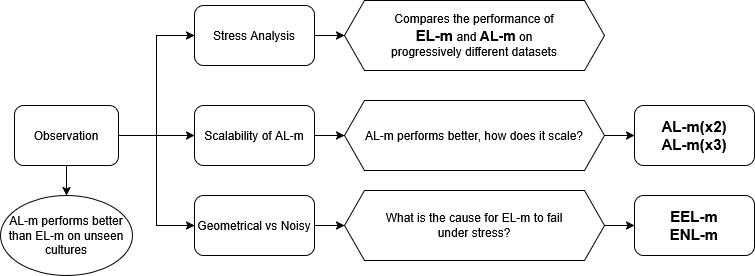}
\caption{Flowchart summarizing the objectives and experimental models analyzed in this work. The characteristics of each model are detailed in Section \ref{subsec:data}.}
\label{fig: flowchart}
\end{figure}

In this work, we analyze how the source of the labels influences model performance and capacity to adapt to images from new cultures. We compare several models based on the YOLOv11 architecture, each designed to examine a specific characteristic (Fig. \ref{fig: flowchart}).

\begin{enumerate} [label=O.\arabic*]
    \item Stress analysis: Models are evaluated on progressively different datasets in order to examine their robustness under distribution shifts. The objective is not to obtain a fully generalist model, but rather to quantify the extent of each model's operational range.

    \item Scalability: Through data augmentation, we examine how increasing the training dataset size affects model robustness under stress conditions.

    \item Geometric vs Noisy contours: To investigate the influence of annotation geometry, the original labels are modified in two complementary ways. One model is trained using labels generated from expert annotations fitted to pure ellipses, while another model is trained using annotations with artificially perturbed boundaries. This comparison allows us to evaluate the effects of each annotation characteristic.
\end{enumerate}

\section{Related Work}
\label{sec:rel_work}

The complexity of cellular features in microscopy images has motivated the adoption of computer vision techniques for automated analysis. Readily available tools exist for images with clean, well-defined features \cite{Bouchet2020,Seong_CAUSE}, but these are not suited for the phase-contrast images analyzed in this work, which present a fundamentally different level of visual ambiguity and morphological complexity. Research has demonstrated that machine learning, and in particular Deep Learning (DL), is suitable for analyzing such complex biological imaging data \cite{Zhu2021ComputerVisionLearning,Stringer2021,Zargari2023}. Once trained, these models enable the automated processing of large-scale datasets.

Instance segmentation in microscopy has been approached through both unsupervised and supervised strategies. Unsupervised methods excel at grouping pixels sharing common characteristics but struggle to separate touching or overlapping individual instances—a critical requirement for neuronal analysis \cite{hamilton2022unsupervised,Seong_CAUSE}. Supervised methods address this by learning from annotated images, yet they introduce a dependency on the quality and availability of training labels, and work exists that aims to improve the quality of existing annotations \cite{Zhang2023FDA,Vdineanu2024}. It is widely assumed in the field that higher annotation fidelity leads to better model performance; consequently, substantial effort is invested in producing expert-curated ground-truth annotations.

However, the relationship between annotation quality and model generalization remains underexplored. Label noise has been studied primarily as an obstacle to overcome \cite{Zhou2025}, where label noise is understood as explicitly wrong labels. In biomedical imaging, inter-rater variability studies \cite{Sukegawa2024} have documented systematic differences between human annotators, but the consequences of these differences for cross-domain generalization are rarely investigated. Most evaluations are conducted on held-out data drawn from the same experimental distribution as the training set. The question of whether labels that faithfully capture every morphological detail of instances produce models that generalize robustly to different image distributions remains open.

Our model has to perform simultaneous object identification and segmentation of neurons in phase-contrast images. Models that focus solely on detection or segmentation typically optimize for only one of these objectives during training. This work requires not only identifying regions containing neurons but also separating each individual instance. Our previous work \cite{MBEC_Paper} demonstrated that a model architecture integrating both detection and segmentation objectives in its training loss achieves superior performance. This architecture is realized in the YOLOv11 deep learning model \cite{Jocher_Ultralytics_YOLO_2023}, pretrained for general computer vision tasks.

Regarding evaluation practices, most studies in microscopy instance segmentation assess model performance on held-out data drawn from the same experimental distribution as the training set, typically using metrics such as Intersection over Union (IoU) or the Area Under the Curve (ROC-AUC). While these evaluations demonstrate model capability under matched conditions, they do not reveal how models behave when imaging conditions vary. When cross-domain testing is performed, it frequently reveals performance degradation that in-distribution metrics alone cannot anticipate, and no reference has been found that explores the influence of the geometric part of the labels.

Our research builds upon the mentioned work, by adapting these approaches to our dataset and measuring the performance each model achieves on new data, both real and synthetic. The following section describes the methods from which the results are obtained. 

\section{Materials and Methods}
\label{sec:means_methods}

\subsection{Dataset}
\label{subsec:data}

The data used in this study originate from two sources: our own images in phase-contrast obtained from the cerebellum of 6–7-day-old mice and synthetic neuron-like cells from \href{https://bbbc.broadinstitute.org/BBBC005}{BBBC005v1} from the Broad Bioimage Benchmark Collection \cite{Ljosa2012}. Several sources are necessary for an accurate analysis of the model's performance with respect to its stability. 

\begin{figure}[ht]  
\centering
\begin{subfigure}{0.28\textwidth}
\includegraphics[alt={Phase-contrast image of the culture, very dense in features and complex to analyze},width=\linewidth]{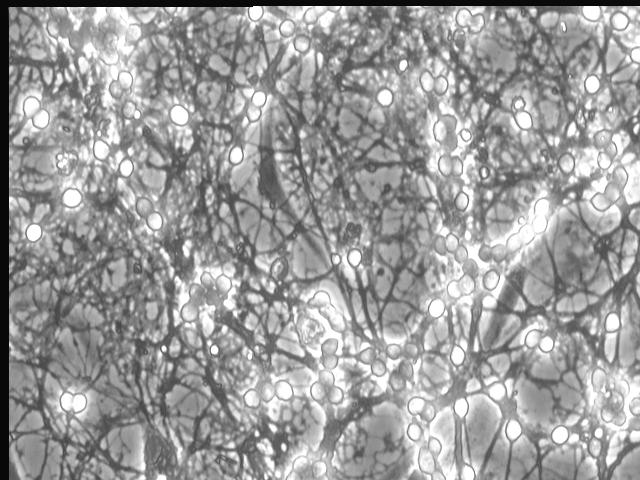}
\caption{\centering Source phase-contrast image\newline}
\end{subfigure}
\begin{subfigure}{0.28\textwidth}
\includegraphics[alt={Fluorescent image, clearly showing the neurons in bright white on top of a dark background},width=\linewidth]{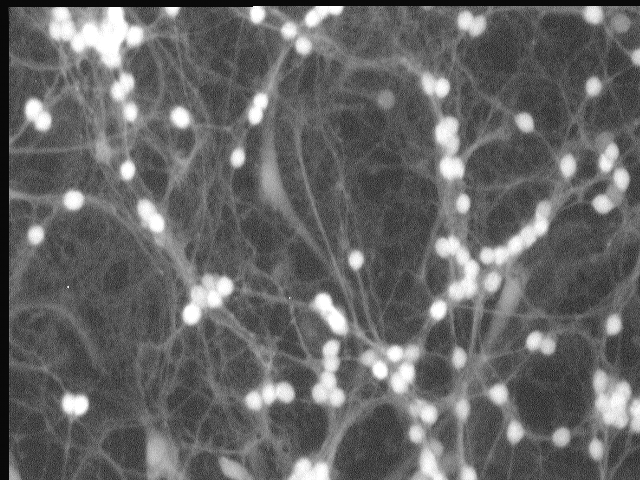}
\caption{\centering Image stained with the fluorescent technique.}
\end{subfigure}
\begin{subfigure}{0.28\textwidth}
\includegraphics[alt={Another phase-contrast image, similar to the first subimage but with slightly different lighting.},width=\linewidth]{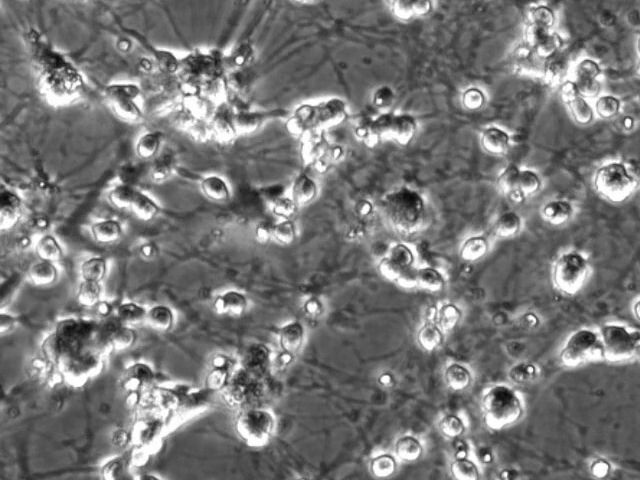}
\caption{\centering Phase-contrast image from the time-lapse source.}
\end{subfigure}

\caption{Representative images of our own dataset, obtained through microscopy.}
\
\label{fig: OwnDataSet}
\vspace{-0.9cm}
\end{figure}

The cultured neurons are allowed to grow and develop until they reach maturity, when they are put under stress conditions. With respect to the control cultures, the number of healthy neurons decays over time. The various cultures and conditions in the dataset ensure the necessary variability in the data, allowing robust DL training. Fig. \ref{fig: OwnDataSet} presents examples of the images that are part of the dataset. The phase-contrast images contain a high density of cellular and background features, meanwhile the fluorescent image provides clearer neuron visualization. As noted before, fluorescence has the drawback of affecting neuron viability and thus rendering the culture unusable for future experiments. 

Phase-contrast images such as those in Figure \ref{fig: OwnDataSet}.a were acquired using a standard phase-contrast microscope equipped with an Olympus IMT-2 digital camera and a Sony SPT-M308CE video camera. For each selected field of view, both phase-contrast and fluorescence images were taken, to highlight specific cellular features such as stained neuron somas. This dual-modality approach ensures each field has a corresponding pair of images, enabling precise alignment between the structural images and their annotations. This dataset (D-PhC) is used as the training data and consists of 746 diverse images and is further divided into two subsets, labeled by experts (EL-d) and labeled through the algorithm (AL-d). Each of the datasets, respectively, are used for the training of the already examined EL-m (Expert-label model) and AL-m (Algorithm-label model) \cite{VP-RioAngel2026Labels}.

Figure \ref{fig: OwnDataSet}.c shows a phase-contrast image from a time-lapse (TL) microscope. We selected and annotated several distinct frames to be used as another test dataset for the model. This dataset, obtained using the same technique, has differences with respect to the training dataset. The time-lapse microscope is able to maintain the culture under optimal conditions while taking images, allowing for a sustained analysis. Images were acquired every 10 minutes over a 48 hour period. The images obtained this way form the time-lapse dataset (D-TL) and they consist of 40 images. They are around the 10\% of the number of training images, complying with the usual 70/20/10 split for training, validation and test.

\begin{figure}[ht]  
\centering
\begin{subfigure}{0.4\textwidth}
\includegraphics[alt={Synthetic cells in white on top of a black background, they appear slightly out of focus.},width=\linewidth]{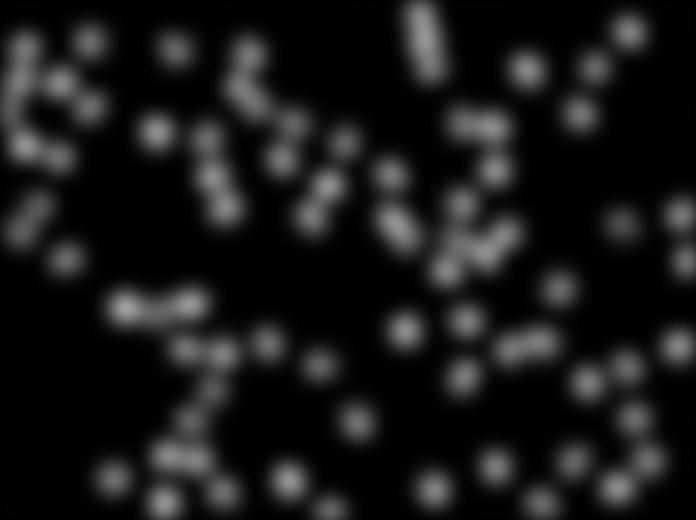}
\caption{\centering Synthetic image data example, cells are slightly out of focus.}
\end{subfigure}
\begin{subfigure}{0.4\textwidth}
\includegraphics[alt={Binary mask showing the ground-truth locations on the cells in the iamge.},width=\linewidth]{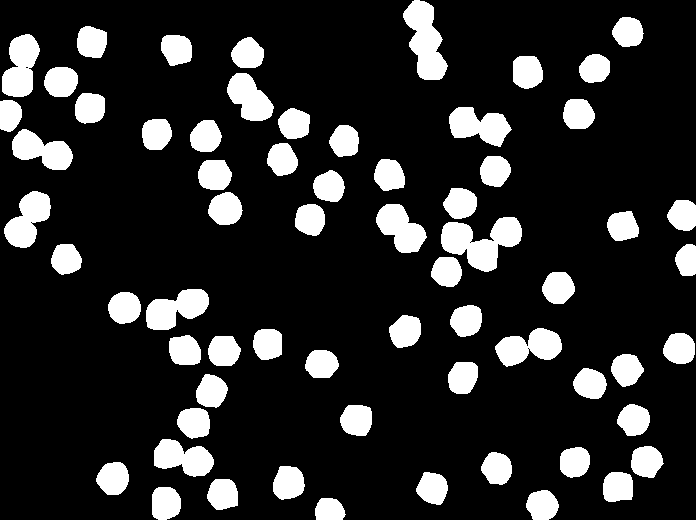}
\caption{\centering Corresponding ground-truth mask.\qquad\qquad}
\end{subfigure}

\caption{Synthetic cell image with the corresponding ground-truth mask from \cite{Ljosa2012}.}

\label{fig: SynthDataSet}
\vspace{-0.7cm}
\end{figure}

The synthetic dataset (D-Sy), exemplified in Figure \ref{fig: SynthDataSet}, consists of 9600 images of simulated neuron-like cells on a black background. Public datasets of phase-contrast neuronal cultures with instance-level annotations are scarce. Although general-purpose cell segmentation benchmarks such as LIVECell~\cite{Edlund2021} and the Cellpose dataset~\cite{Stringer2021} are widely used, their imaging modalities, cell morphologies, and background characteristics differ substantially from the cerebellar neuron cultures analyzed in this work. Using these datasets would conflate annotation effects with cross-domain variability, making it difficult to isolate the influence of label geometry on model generalization. BBBC005v1 was selected because its neuron-like circular morphology on a clean background represents a controlled extreme of the distribution shift axis: it retains the essential geometric structure of neuronal somas while removing all culture-specific texture and background interference. This makes it suitable as a stress-test of whether models have learned shape-based or appearance-based features, which is the specific question addressed by O.1. The absence of instance-level separation in the ground-truth masks limits quantitative interpretation and restricts the comparison to a qualitative level, as discussed in Section~\ref{sec:conc}.

\begin{table} [ht]
\centering
\SetTblrInner{rowsep=1mm}
\begin{tblr}{
  colspec={Q[r, wd=1cm]|Q[c, wd=1.4cm]|Q[c, wd = 1.6cm]|Q[c, wd=1.5cm]|Q[c, wd=4cm]|},
  hline{1-Z} = solid,  
  vline{1-Z} = solid,  
  row{1} = {font=\bfseries},  
  row{2-Z} = {m},
  vline{1} = {2-Z}{solid}
}
\cline{2-3}
\SetCell[c=3] {c} {Dataset} & & & \SetCell {c} Model & \SetCell {c} Description \\
\SetCell[r=6] {c} D-PhC (746) & \SetCell[r=3] {c} Experts (373 @70-20-10\%) & EL-d & EL-m & Manual labels from experts \\
{} & & EEL-d & EEL-m & Pure elliptical labels \\
{} & & ENL-d & ENL-m & Extreme noisy labels \\
{} & \SetCell[r=3] {c} Algorithm (373 @70-20-10\%) & AL-d & AL-m & Labels generated by the algorithm from fluorescence \\
{} & & AL-dx2 & AL-m(x2) & Data-augmented AL-d \\
{} & & AL-dx3 & AL-m(x3) & Data-augmented AL-d \\
\SetCell[c=3] {c} D-TL (40) & & & Test & Labeled phase-contrast images from time-lapse. \\
\SetCell[c=3] {c} D-Sy (9600) & & & Test & Synthetic cells\\
\end{tblr}
\vspace{0.3cm}
\caption{Summary table with the nomenclature of all models and the corresponding dataset. Numbers in brackets indicate the number of images in each dataset. The percentages indicate the fraction used for training, validation and test, respectively. Note that 10\% of 373 matches the size of D-TL.}
\label{tab: Dataset-Models}
\vspace{-0.5cm}
\end{table}

The ground-truth annotations are represented as binary masks, where foreground pixels correspond to neuron somas and background pixels represent all other structures.

Table \ref{tab: Dataset-Models} provides a summary of the datasets and their relations to the models trained with each one of them. In summary, these datasets support the training and evaluation of segmentation algorithms in a biologically and technically rigorous setting. They offer a diverse and representative sample of neuronal morphology under various experimental conditions, captured in structural and labeled imaging formats.

\subsection{Label-Generating Algorithm}
\label{subsec:algorithm}

The pipeline used to generate the binary labels composes several steps. The complexity of the phase-contrast images forces the algorithm to work on top of fluorescent images, where the live neurons appear as bright spots on top of a dark background. Although this technique is quite precise in identifying live neurons, all live cells are marked by it. The staining technique to obtain a fluorescent image is used only to generate the labels for the phase-contrast image. The model is designed to work on phase-contrast images, where the density of features is high. The staining technique affects the neuron viability and the evolution of the culture over time. The masks obtained from this staining capture the spatial structure and organization of neurons, while removing the background.

The inner workings of the label generation workflow are described in the following paragraphs. To focus on the geometric characteristics of the culture, the system will work in several steps. Image brightness has to be normalized to account for possible differences between images and cultures. First, all local brightness maxima in the image are identified. A threshold computed through the combination of a Gaussian blur and Otsu's threshold helps separate the foreground from the background. This step intentionally over-segments candidate regions so that the subsequent stages can refine them into the appropriate geometric shapes. Once the locations are identified, the areas are isolated and the contours are detected, keeping only those that produce an ellipse around the maximum location. This segmentation is geometric in essence, extracting and focusing on the geometric features of neurons. The segmentation mask obtained has to be improved since the neurons have an elliptical shape with an imperfect border and do not perfectly follow the shape of an ellipse. To incorporate this in the masks, information from the original image is combined with the mask containing all the ellipses. This adjusts the shape to the actual neuron border and, after several steps applying an erosion-dilation algorithm to remove small artifacts, a faithful mask for the live neurons is obtained. The last step corrects the shape of the individual neurons, keeping the original elliptical essence.

The binary segmentation obtained from the previous part of the pipeline separates individual instances of the neurons, even when they are close together, by drawing a separation between closely packed instances. To avoid destroying this information the order in the erosion-dilation algorithm is critical, since applying dilation first would join the instances together losing that information for the erosion step.

A requirement for this pipeline to succeed is that the neurons in a single image have similar sizes and that it is a feature that tells them apart from other cells that appear in the culture. This is true in the dataset used in the study. 

For the generated masks to be validated, they have to be compared to a ground truth for the same information. The same images were shown to several experts and annotated, serving as the ground truth. We used the metrics at pixel and global level, per-image, to validate the quality of the masks. These are Intersection over Union (IoU), Matthews Correlation Coefficient (MCC) and the Jaccard index. The validation is performed on each image, comparing the generated mask against the expert ground truth. The results of such an algorithm can already be found in the conference proceedings \cite{VP-RioAngel2026Labels}.

\begin{figure}[ht]  
\begin{subfigure}{0.49\textwidth}
\includegraphics[width=\linewidth]{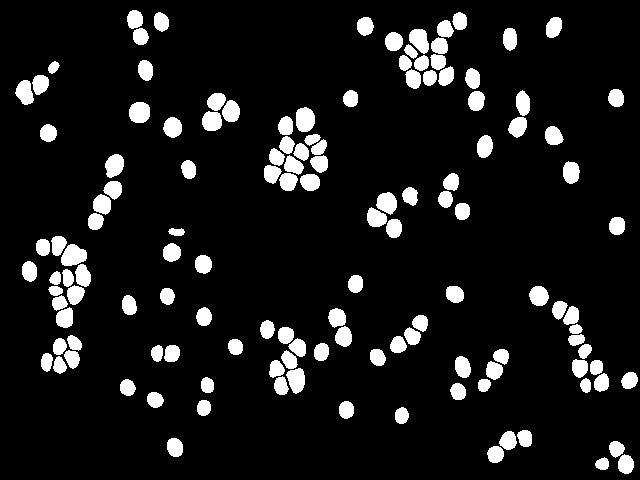}
\caption{\centering Mask generated by the algorithm.}
\end{subfigure}
\begin{subfigure}{0.49\textwidth}
\includegraphics[width=\linewidth]{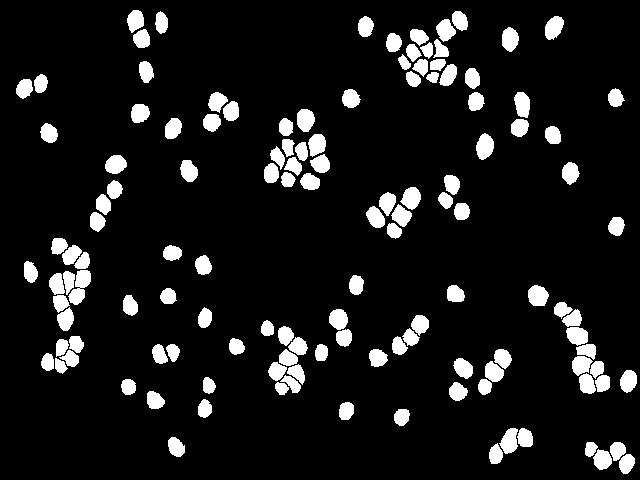}
\caption{\centering Mask generated by the expert.}
\end{subfigure}

\caption{A comparison is shown between the algorithmically-generated mask and a mask generated by an expert. The shapes tend to be more elliptical in (a).}
\label{fig: ComparisonAlgExp}
\vspace{-0.5cm}
\end{figure}

While the two sets of masks are equivalent, as shown by the classification metrics, they are not equal and one characteristic that proves to be different between the masks generated through the algorithmic pipeline and the ground truth is the shape dispersion. Shape dispersion is understood as the overall variety of shapes across the image. The algorithm generates a segmentation based on ellipses and thus all the neurons take that form, with slight deviation from the perfect mathematical shape. The masks generated by the experts show the same elliptical neurons except in the case where many appear clustered or if they appear behind some other artifact. The experts perfectly follow the edges of the visible neuron, which can heavily distort the shape from the ellipses that we know they should have. Figure \ref{fig: ComparisonAlgExp} illustrates a comparison between both types of masks. The expert closely follows the contour of the cells in the image, leaving some with extraneous shapes, especially when they appear superposed. The algorithm focuses more on the geometric aspect of the neuron border, adjusting to ellipses.

The final result of the pipeline is a clean and geometric representation of the individual neurons in the culture. Clustered neurons keep their individual essence in the segmentation, which is a test of the effectiveness of the pipeline. They can be paired with the phase-contrast image to accurately train a segmentation model, where they serve as the ground truth the model has to compare against.

\subsection{Model Training}
\label{subsec:train}

In addition to the models examined in \cite{VP-RioAngel2026Labels}, EL-m and AL-m, several models were trained to compare against.

One strong point of the automated analysis is that the generation speed of the dataset increases dramatically, raising the question of how the algorithmic masks scale the training dataset (O.2). This can be further enhanced through the use of data augmentation. By applying rotations to the AL-d, we increased the amount of images by factors of 2 and 3, obtaining the AL-dx2 and AL-dx3 datasets. These datasets were used to train, under the same conditions, 2 algorithm-labeled models denoted AL-m(x2) and AL-m(x3).

From the EL-d dataset, 2 variations were generated in order to explore how the geometric characteristics of the labels influence the training process (O.3). For this, OpenCV's function fitEllipse was used to generate a dataset where all labels are derived from ideal ellipse contours, obtaining the EEL-d dataset, used to train the EEL-m model. The other extreme of the spectrum was obtained by applying a coherent random noise distribution to the edges of the existing labels. After applying Gaussian smoothing, the edges of the neurons do not resemble a perfect geometric form or the manual label. This dataset, ENL-d, is used in the training of the ENL-m. Both models are compared, together with the EL-m to analyze how these modifications affect the resulting models.

Empirically, EL-m based training exhibited earlier convergence, stabilizing around 100 epochs, prompting an early stopping strategy to prevent overfitting. Conversely, AL-m continued to improve and stabilize around 250 epochs, justifying full-length training by maintaining the patience parameter fixed at 100 epochs. In all training runs the patience parameter to the YOLO training was set to 100 epochs.

This approach ensures that we cover the range for the training datasets and are able to analyze how each model performs under the conditions in the Introduction \ref{sec:int}, providing an unbiased estimate of performance across wide expert and algorithmically-generated annotations.

\section{Results and Discussion}
\label{sec:res_disc}

\subsection{O.1 Stress analysis}

Since EL-m achieves higher training performance, it is important to determine whether this advantage persists when the models are applied to increasingly different datasets. The objective of this experiment is therefore to evaluate the robustness and generalization capability of the two masking strategies under progressively larger distribution shifts. Each model is evaluated on three datasets.
\begin{enumerate}
    \item D-PhC (cross): Unseen data from D-PhC used for the training (Fig. \ref{fig: OwnDataSet}.a). EL-m is evaluated on AL-d and AL-m is tested against EL-d.
    \item D-TL: Images obtained from a different microscope but similar in characteristics to the training dataset (Fig. \ref{fig: OwnDataSet}.c)
    \item D-Sy: Synthetic cell images (Fig. \ref{fig: SynthDataSet}.a)
\end{enumerate}

The three validation datasets were selected to represent progressively larger departures from the training distribution. D-PhC (cross) evaluates transfer between cultures acquired under similar imaging conditions, D-TL introduces substantial differences in illumination and appearance while preserving neuronal morphology, and D-Sy removes most image-specific information and retains only simplified geometric structures. This progression allows us to assess whether the models rely primarily on image appearance or on morphological features that remain stable across domains.

\begin{figure}[ht]  
\centering
\begin{subfigure}{0.4\textwidth}
\includegraphics[alt={See the text}, width=\linewidth]{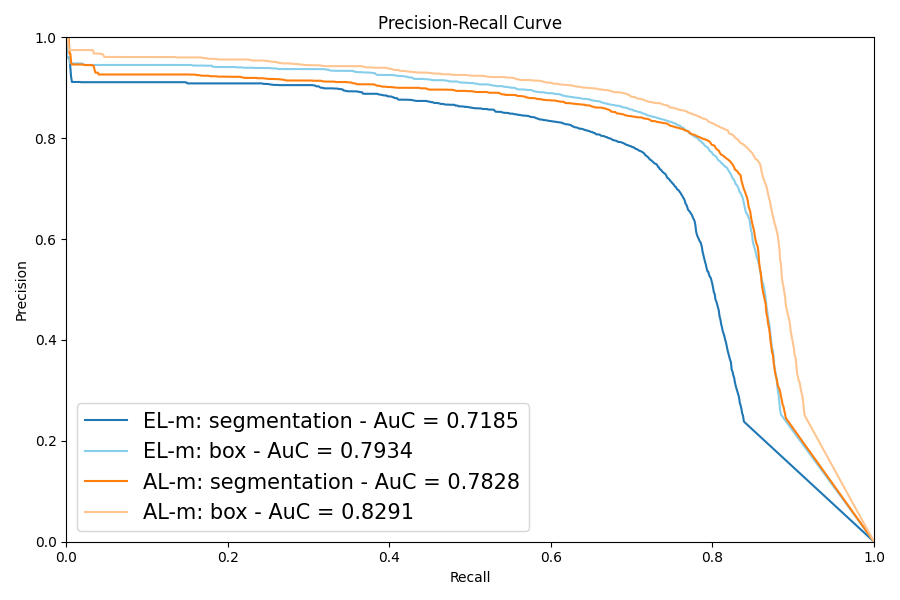}
\caption{\centering D-PhC (cross)}
\end{subfigure}
\begin{subfigure}{0.4\textwidth}
\includegraphics[alt={See the text}, width=\linewidth]{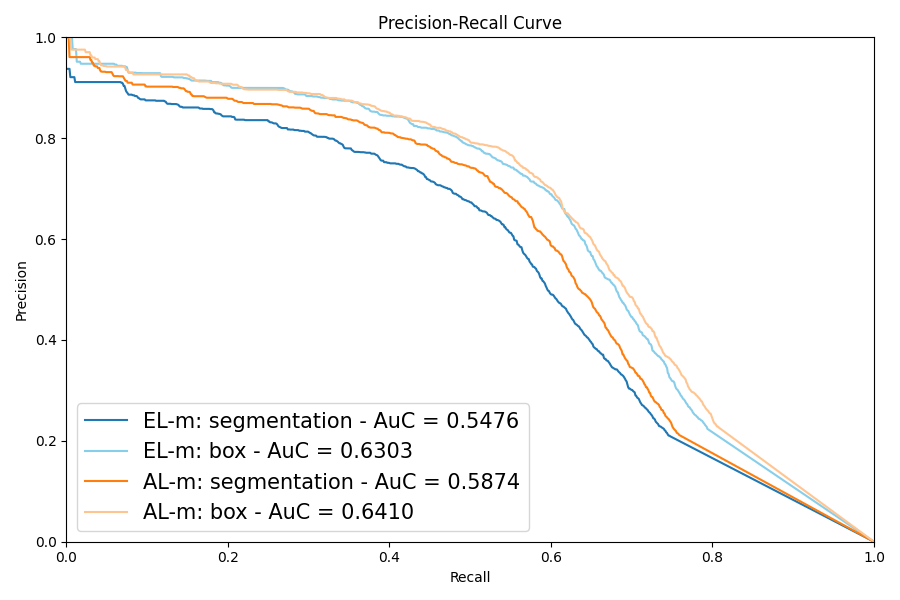}
\caption{\centering D-TL}
\end{subfigure}

\begin{subfigure}{0.4\textwidth}
\includegraphics[alt={See the text}, width=\linewidth]{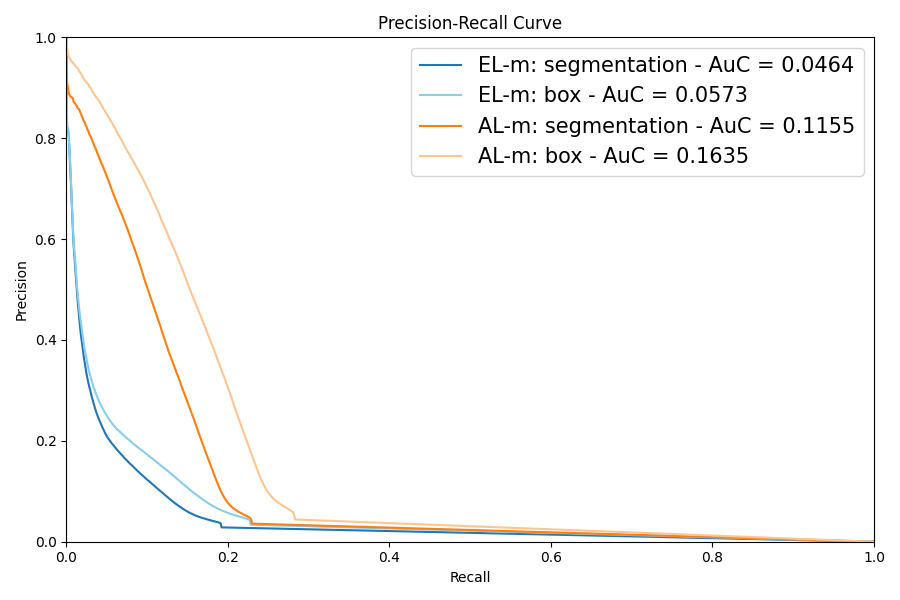}
\caption{\centering D-Sy}
\end{subfigure}

\caption{Validation results comparing the models trained with the expert generated masks (EL-m) and the algorithmically-generated masks (AL-m). All numerical results correspond to the mAP@0.5.}
\label{fig:Validation-Plots}
\vspace{-0.5cm}
\end{figure}

Figure \ref{fig:Validation-Plots} provides the validation assessment of the models with respect to the various datasets used in this experiment. Figure \ref{fig:Validation-Plots}.a presents how AL-m (in orange) obtains better metrics on EL-d than EL-m (in blue) obtains on AL-d. This trend is further examined in the following analyses. When stress-validating the models with increasingly harder datasets, AL-m exhibits greater generalization capability. The time-lapse neuron images have different illumination and the neurons show more three-dimensional shapes (see Fig. \ref{fig: OwnDataSet}.a and Fig. \ref{fig: OwnDataSet}.c). The overall morphology is preserved, whereas the intensity patterns within the neurons differ substantially. For a dataset that differs substantially from the training data, consisting of purely geometric information with no interference of the background or the inside of the neurons, the AL-m performs substantially better than EL-m. In all the subplots, the orange curves, corresponding to the AL-m, appear higher than the blue EL-m. The metrics suggest that both models fail to identify neurons in the synthetic images, nevertheless visual inspection demonstrates how AL-m is able to correctly detect the shapes in the image while EL-m doesn't provide any clear segmentation.

\begin{figure}[ht]  
\centering
\begin{subfigure}{0.4\textwidth}
\includegraphics[alt={No identifications are shown in the image, detection fails generally.}, width=\linewidth]{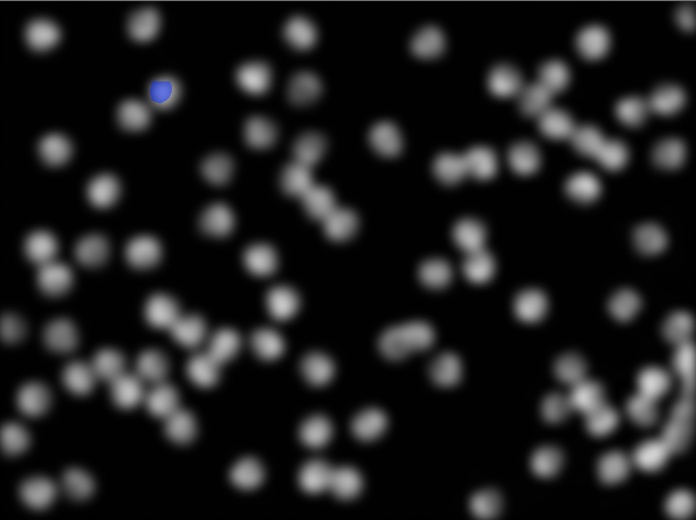}
\caption{\centering EL-m}
\end{subfigure}
\begin{subfigure}{0.4\textwidth}
\includegraphics[alt={Most of the synthetic cells have been segmentated using a blue tint.}, width=\linewidth]{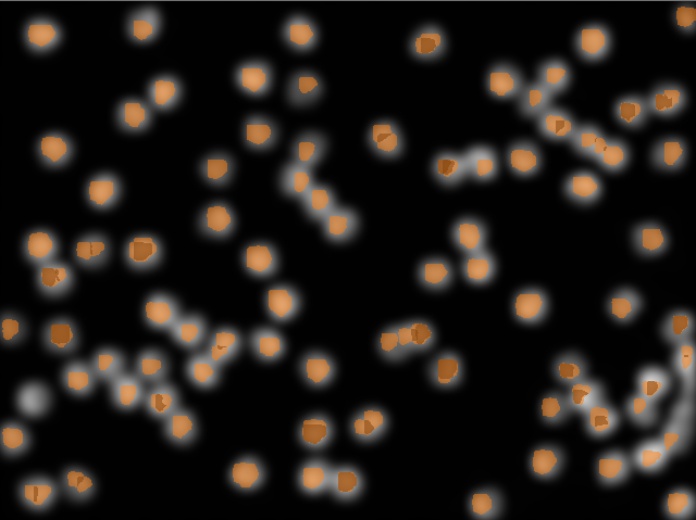}
\caption{\centering AL-m}
\end{subfigure}

\caption{Prediction of the models EL-m and AL-m on a sample image from the synthetic dataset.}
\label{fig: ComparisonSynth}
\end{figure}

Fig. \ref{fig: ComparisonSynth} indicates that the quantitative metrics do not fully reflect the segmentation quality obtained by AL-m. This may be explained by the fact that the provided masks within the dataset are not separated by instances, and the evaluation procedure combines both the segmentation and box validation metrics.

\begin{table}
\centering
\SetTblrInner{rowsep=1mm}
\begin{tblr}{
  colspec={Q[r, wd=3cm]|Q[c, wd=3cm]|Q[c, wd=3cm]|},
  hline{2-Z} = solid,  
  vline{2-Z} = solid,  
  cell{1}{1} = {c},    
  row{1} = {font=\bfseries},  
  vline{1} = {2-Z}{solid},
}
\cline{2-3}
\SetCell{c} {} & \textbf{EL-m} & \textbf{AL-m} \\
\textbf{Training} & 0.910/0.949 & 0.847/0.866 \\
\textbf{D-PhC (cross)} & 0.7185/0.7934 & 0.7828/0.8291 \\
\textbf{D-TL} & 0.5476/0.6303 & 0.5874/0.6410 \\
\textbf{D-Sy} & 0.0464/0.0573 & 0.1155/0.1635\\
\end{tblr}
\vspace{0.3cm}
\caption{Summary table showing the results of the model across all validation runs, with the training results for reference (segmentation/box).}
\label{tab: Results}
\vspace{-1cm}
\end{table}

Table \ref{tab: Results} summarizes the experiments and presents the numerical values so that the evolution can be seen. The column AL-m clearly shows higher metrics than that of the EL-m. It supports our hypothesis that morphological information plays an important role in the generalization capability of the model. The time-lapse images show different inner pixel features in the cells, but the shape remains elliptical. This is likely the main factor contributing to the improved performance, a conclusion further supported by the synthetic-data validation. The last validation dataset consists primarily of elliptical shapes with no information inside or outside the cells, forcing the model to reason based on shape. Under these circumstances the AL-m model obtains meaningful segmentation, whereas EL-m, which appears to rely less on shape information, obtains a blank segmentation.  

\subsection{O.2 Scalability}

Automatic mask generation enables rapid dataset expansion without incurring additional annotation cost. This experiment evaluates whether increasing the amount of automatically labeled training data improves generalization performance under distribution shift. To do so, augmented versions of AL-d were generated by applying random rotations to each image-mask pair, increasing the dataset size by factors of two and three to obtain AL-dx2 and AL-dx3 respectively. Rotations were chosen as the augmentation strategy because they preserve the elliptical morphology of neuronal somas while introducing viewpoint variability, without altering the geometric characteristics of the masks that are hypothesized to drive generalization. These datasets were used to train AL-m(x2) and AL-m(x3) under the same conditions as AL-m, and the resulting models were subsequently evaluated on D-TL.

\begin{figure}[ht]  
\centering
\begin{subfigure}{0.4\textwidth}
\includegraphics[alt={The orange plot (AL-m(x2)) performs better than the model with no data augmentation, the graph is closer to the top-right corner.}, width=\linewidth]{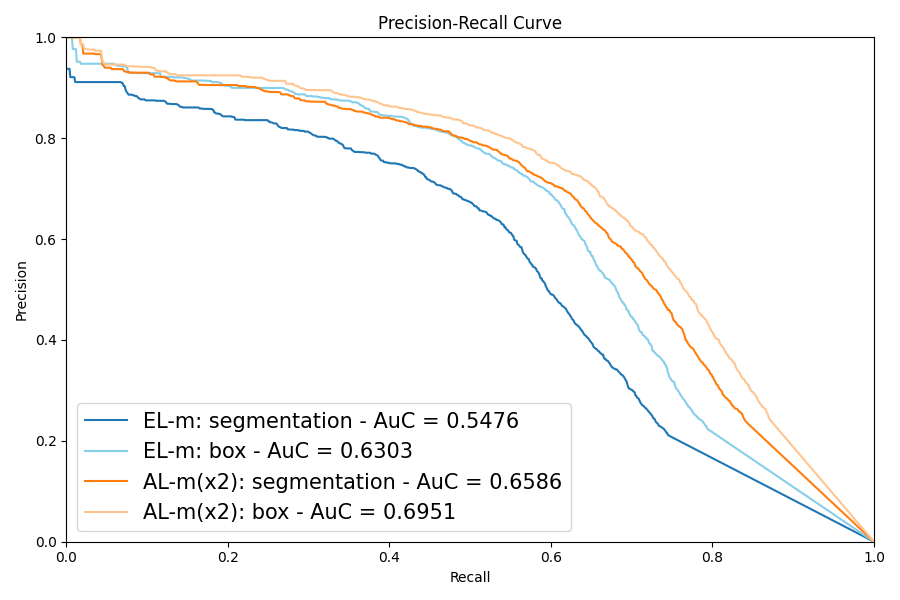}
\caption{\centering AL-m(x2)}
\end{subfigure}
\begin{subfigure}{0.4\textwidth}
\includegraphics[alt={AL-m(x3) keeps the trend and performs even better}, width=\linewidth]{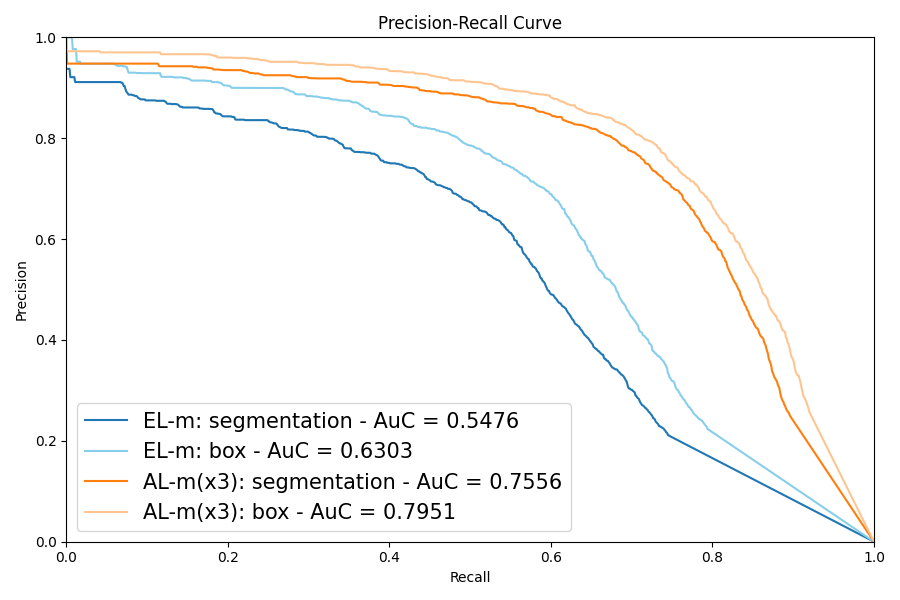}
\caption{\centering AL-m(x3)}
\end{subfigure}

\caption{Performance of the models AL-m(x2) and AL-m(x3) on D-TL, compared against the EL-m baseline. Results are expressed as Precision-Recall AuC. Note that AuC and mAP@0.5 are related but distinct metrics; Table~\ref{tab: Results} reports mAP@0.5 for cross-comparison with O.1.}
\label{fig: DataAugVal-TL}
\end{figure}

Validation on D-TL demonstrates a consistent performance improvement as the training dataset size increases: AL-m(x2) reaches a segmentation AuC of $0.659$ and AL-m(x3) reaches $0.756$, compared to the EL-m baseline of $0.548$. Since D-TL differs substantially from the training data in illumination and apparent cell morphology, this progression suggests that the additional automatically generated samples improve cross-domain robustness rather than merely reinforcing dataset-specific characteristics. Notably, AL-m(x3) surpasses EL-m on D-TL by a margin of $0.208$ in segmentation AuC, despite EL-m having access to expert-curated annotations. This result indicates that the combination of geometrically consistent labels and increased data volume yields compounding generalization benefits that expert annotation alone cannot achieve at equivalent dataset sizes.

These findings demonstrate the practical scalability of the proposed labeling strategy. Because additional training data can be generated automatically from fluorescence images without manual intervention, model performance can be systematically improved while avoiding the substantial time and cost associated with expert labeling. This is particularly relevant for long-term time-lapse experiments, where the volume of frames to annotate would render manual labeling infeasible.

\subsection{O.3 Geometric and Noise}

The results of O.1 suggest that morphological information contributes to the improved generalization of AL-m. To investigate which mask characteristics are responsible for this effect, two extreme masking strategies were evaluated: EEL-m, based on idealized ellipses, and ENL-m, based on highly irregular contours. These models represent opposite ends of the geometry-noise spectrum and allow the contribution of each factor to be examined independently. EL-m and AL-m are included as reference baselines.

\begin{table}
\centering
\SetTblrInner{rowsep=1mm}
\begin{tblr}{
  colspec={Q[r, wd=2.5cm]|Q[c, wd=2.5cm]|Q[c, wd=2.5cm]|},
  hline{2-Z} = solid,
  vline{2-Z} = solid,
  cell{1}{1} = {c},
  row{1} = {font=\bfseries},
  vline{1} = {2-Z}{solid},
  row{2} = {bg=gray!10},
  row{5} = {bg=gray!10},
}
\cline{2-3}
\SetCell{c} {} & \textbf{Internal} & \textbf{AL-d} \\
\textbf{EL-m}  & 0.910/0.949 & 0.734/0.794 \\
\textbf{EEL-m} & 0.670/0.845 & 0.275/0.416 \\
\textbf{ENL-m} & 0.319/0.497 & 0.623/0.653 \\
\textbf{AL-m}  & 0.847/0.866 & 0.787/0.829 \\
\end{tblr}
\vspace{0.3cm}
\caption{Results of all models in internal validation and cross-evaluation 
against AL-d. EL-m and AL-m are reference baselines from the original study. 
Values represent mAP@0.5 for segmentation and box detection respectively.}
\label{tab:Results-EEL-ENL}
\vspace{-1cm}
\end{table}

Table~\ref{tab:Results-EEL-ENL} reveals a clear inversion between internal and cross-evaluation performance. EEL-m achieves competitive internal metrics (0.670) but collapses on AL-d (0.275), falling well below the EL-m baseline (0.734). This suggests that idealized elliptical masks cause the model to overfit to a synthetic geometric domain that does not transfer to biologically realistic contours. ENL-m, conversely, obtains low internal metrics (0.319) due to the inconsistency introduced by random boundary perturbation, yet recovers substantially on AL-d (0.623), approaching the EL-m baseline. This indicates that noisy contours preserve instance-level features relevant for transfer, even when they prevent consistent in-distribution learning. Critically, neither model reaches the cross-evaluation performance of AL-m (0.787), which represents the upper bound of this spectrum.

Preliminary Grad-CAM analysis revealed that EEL-m attributed substantial importance to dark border regions present in the original images. To evaluate whether this artifact influenced the results, all images were cropped to remove the border regions, and the models were retrained from scratch. The performance of cross-evaluation changed only marginally (EEL-m: $0.262 \rightarrow 0.275$, ENL-m: $0.626 \rightarrow 0.623$), confirming that the performance degradation observed in EEL-m cannot be attributed to the padding artifact. The persistence of the collapse after border removal indicates that the failure is intrinsic to the geometric simplification imposed by idealized elliptical masks.

Notably, the training and validation datasets consist of identical images with different mask definitions, which isolates the effect of mask construction while minimizing variation in image content. Neither model demonstrates sufficient robustness to serve as a practical general-purpose segmentation model, as further evidenced by their low performance on D-TL (EEL-m: $0.071/0.137$, ENL-m: $0.256/0.309$). These models are not intended as deployable alternatives to EL-m or AL-m, but rather as controlled probes of the label geometry spectrum.

Taken together, the results demonstrate that neither idealized geometry nor highly irregular contours alone are sufficient for robust generalization. The label-generating algorithm described in Section~\ref{subsec:algorithm} produces masks that occupy the intermediate region of this spectrum: ellipse-guided fitting followed by morphological refinement yields contours that are geometrically consistent without being synthetically rigid. This balance appears to be the key factor underlying the superior cross-domain performance of AL-m, suggesting that the goal of annotation is not to maximize boundary fidelity, but to encode the morphological invariants that remain stable across imaging conditions.

\section{Conclusions and Future Work}
\label{sec:conc}

This work investigated how the nature of segmentation labels influences the robustness and generalization capacity of deep learning models for neuronal instance segmentation in phase-contrast microscopy. While expert annotations provide highly detailed representations of neuronal contours, the results show that preserving every local boundary irregularity does not necessarily produce the most transferable model. Instead, labels that emphasize stable geometric structure lead to improved robustness on out-of-distribution data. Such findings suggest that higher annotation fidelity does not lead to better model generalization.

Several limitations of this study should be acknowledged. The dataset originates from a single laboratory and imaging setup, which may limit the generalizability of the conclusions to other phase-contrast microscopy platforms or neuronal culture protocols. The training set consists of 373 images per annotation strategy, a size that is sufficient for the comparisons presented here but may not capture the full variability of real-world acquisition conditions. Furthermore, the experiments in O.3 were conducted with a reduced batch size of 4 due to hardware constraints, which may affect the absolute metric values reported for EEL-m and ENL-m, although the relative ordering between models is expected to remain consistent. Finally, the synthetic dataset D-Sy does not include instance-level separation in its ground-truth masks, which limits the quantitative interpretation of results on that subset and restricts the comparison to a qualitative level.

The proposed label-generation pipeline produces segmentation masks that retain the essential morphology of neuronal somas while enforcing geometric consistency through ellipse-guided refinement. Although models trained on expert annotations achieved superior performance on data drawn from the original dataset, models trained on algorithmically-generated labels generalized more effectively to increasingly different datasets, including time-lapse microscopy and synthetic neuron-like images. This behavior suggests that geometrically consistent annotations encourage the model to learn invariant structural features rather than dataset-specific texture or contrast patterns.

This work demonstrates that algorithmically-generated labels provide a scalable alternative to manual annotation. Combined with data augmentation, the proposed pipeline enables the rapid construction of larger training datasets while maintaining or improving robustness under distribution shifts. This considerably reduces the manual effort required for long-term neuronal viability studies and opens the possibility for sustained automated analysis of large time-lapse experiments, where manual labeling of the full frame sequence would be entirely infeasible.

The experiments further demonstrate that annotation style influences generalization more strongly than annotation precision alone. The comparison between purely elliptical masks and strongly perturbed noisy masks indicates that neither extreme is sufficient. While extreme noise trained poorly, it presents a surprising recovery during cross-domain evaluation, suggesting that contour perturbation may act as a regularization mechanism. The best-performing models emerge from a balance between geometric regularity and natural morphological variation. Future work could explore this observation further; robust segmentation models benefit from annotations that encode the stable structure of the target objects while tolerating moderate boundary uncertainty.

The central finding of this work challenges a common assumption in biomedical image analysis: that higher annotation fidelity leads to better model generalization. The results consistently show the opposite---that labels encoding geometric invariants, even at the cost of boundary precision, produce more transferable models across a range of imaging conditions and distribution shifts. This principle may extend beyond neuronal segmentation to other biomedical tasks where expert annotations capture dataset-specific morphological variability rather than the stable structural features the model needs to learn. Future work should expand the evaluation to a broader range of microscopy platforms, neuronal cultures, and acquisition protocols in order to further characterize the limits of the proposed generalization strategy.

\bibliographystyle{splncs04}

\bibliography{bibliography}

\end{document}